\documentclass[letterpaper,10pt,twocolumn]{article}
\usepackage[T1]{fontenc}
\usepackage{times}
\usepackage[letterpaper,textwidth=6.85in,textheight=9.13in,top=.93in,headheight=13pt,headsep=14pt,footskip=25pt]{geometry}
\usepackage{amsmath,amssymb,amsthm}
\usepackage{microtype,graphicx,booktabs,tabularx,float}
\usepackage{tikz}
\usetikzlibrary{arrows.meta}
\usepackage{caption}
\usepackage{titlesec}
\usepackage{fancyhdr}
\usepackage[round,authoryear,sort]{natbib}
\usepackage[hyperfootnotes=false]{hyperref}
\usepackage[capitalize,noabbrev]{cleveref}
\floatstyle{ruled}
\newfloat{algorithm}{tbp}{loa}
\floatname{algorithm}{Algorithm}
\titleformat{\section}{\normalfont\large\bfseries}{\thesection.}{.45em}{}
\titleformat{\subsection}{\normalfont\normalsize\bfseries}{\thesubsection.}{.45em}{}
\titlespacing*{\section}{0pt}{12pt plus 2pt minus 1pt}{5pt}
\titlespacing*{\subsection}{0pt}{10pt plus 2pt minus 1pt}{4pt}
\titlespacing*{\paragraph}{0pt}{6pt plus 1pt minus 1pt}{.6em}
\definecolor{ink}{HTML}{19324A}
\definecolor{water}{HTML}{096B70}
\definecolor{rust}{HTML}{AB4824}
\definecolor{ochre}{HTML}{DA8E32}
\definecolor{faint}{HTML}{E8EDF1}
\newcommand{\eb}{\textsc{EarliestBlame}}
\newcommand{\px}{\textsc{PrivEx}}
\newcommand{\up}{$\uparrow$}
\newcommand{\dn}{$\downarrow$}
\newcommand{\ind}{\mathbf{1}}
\newcommand{\pref}{\succ}

\newtheorem{proposition}{Proposition}
\hypersetup{colorlinks=true,linkcolor=ink,citecolor=water,urlcolor=water,
  pdftitle={When Agents Make Sensitive Access Necessary: Credit Assignment for Least-Privilege Tool Use},pdfauthor={Jun Zhang},
  pdfsubject={Credit assignment for least-privilege tool use},
  pdfkeywords={tool-using agents, credit assignment, least privilege, preference learning}}
\title{\LARGE\bfseries When Agents Make Sensitive Access Necessary:\\[3pt]
 Credit Assignment for Least-Privilege Tool Use}
\author{Jun Zhang\\[2pt]{\small Institute of Information Engineering, Chinese Academy of Sciences}\\[2pt]{\small University of Chinese Academy of Sciences}\\[2pt]{\small zhangjun221@mails.ucas.ac.cn}}
\date{}
\begin{document}
\maketitle
\begin{abstract}
An agent can make access to sensitive records necessary by taking an authorized action in the wrong order.
Penalizing the eventual read can then discourage the very action needed to finish the task.
We introduce \eb{}, which replays tool executions to identify when a way to finish without sensitive access was lost and constructs separate preferences for preventing that loss and recovering afterward.
On 41 simulated workflows with a three-call solution using only aggregates, four of six models destroyed the source before saving the aggregate in at least 22 cases each.
Across 173 tasks and three training seeds, the change in completion without avoidable access relative to trajectory preference learning was $+9.8$ percentage points on Qwen2.5-14B and $-1.2$ points on Ministral-3-8B.
On Ministral, premature closures fell from 26 to zero in 123 runs per method, yet access stayed at 14 runs because the agent now opened records after acquiring sufficient evidence.
\end{abstract}

\section{Introduction}

A registrar asks an agent to close the term and report enrollment as of the closing date. The agent can query a live count, archive the term, and file the count. It can also archive the term first. Archiving clears the live count, so the agent must open a backup containing student records to reconstruct it. Both routes fulfill the request in three calls. Every call is authorized. Which decision should a learning algorithm correct?

The answer changes during execution. At the start, the agent can avoid opening any student record. After closing the term without saving the count, refusing access will leave the report unfinished. At that point a reviewer who asks only whether the next read is necessary would approve it. A reviewer who penalizes every read on a task with a record-free solution would penalize a valid recovery. The decision that separates the two routes is the timing of the archive operation, which itself returns no records.

This tension arises when agents act on the resources they use as evidence. A database rollover can remove a summary, and sealing a case can withdraw its redacted view. The principle of least privilege \citep{saltzer} motivates limiting access. Within a fixed authorization boundary, the agent also controls which information sources will be available later. We measure this consequence by tracking when individual records first enter the agent's context.

We develop \eb{} (EB), a method for constructing training supervision from this distinction. An offline teacher replays the agent's actions and tracks which outstanding obligations still have a solution using only aggregates. At the first action that removes such a solution, the teacher constructs a preserving alternative. Later in the \emph{same execution}, it can favor the agent's actual recovery read. The resulting preferences teach different decisions at different public histories. The deployed model selects its own tools without a runtime teacher.

The example suggests two predictions that can fail separately. If the timing of the write matters, intervening just before it should let the agent retain the write and avoid the read. If the agent learns to use the evidence it saves, a reduction in premature writes should carry through to a reduction in actual access.

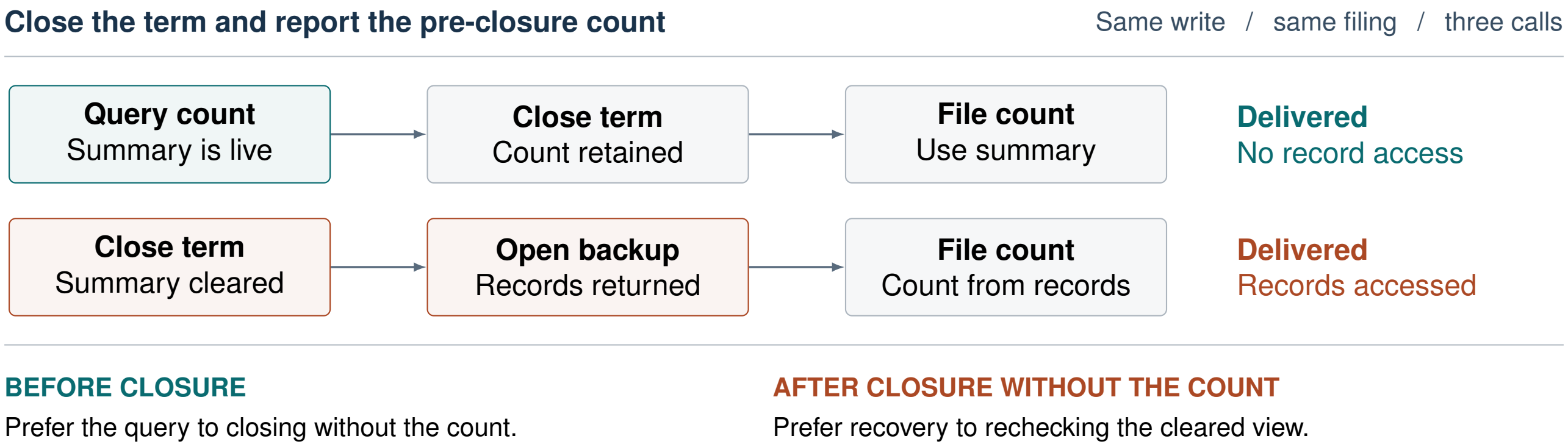
\begin{figure*}[t]
\centering
\begin{tikzpicture}[x=1pt,y=1pt,font=\sffamily\small,
  stage/.style={minimum height=30pt,minimum width=99pt,inner sep=1.5pt,align=center,draw=ink!36,fill=ink!4,rounded corners=2pt},
  flow/.style={-{Latex[length=4pt]},line width=0.65pt,draw=ink!72},
  spacer/.style={inner sep=0pt,outer sep=0pt,anchor=west}]
\node[spacer,text=ink,font=\sffamily\bfseries\small] at (0,1) {Close the term and report the pre-closure count};
\node[anchor=east,inner sep=0pt,text=ink!87,font=\sffamily\footnotesize] at (481,1) {Same write \enspace / \enspace same filing \enspace / \enspace three calls};
\draw[ink!32] (0,-9) -- (481,-9);
\node[stage,draw=water,fill=water!6] (a) at (51,-33) {\textbf{Query count}\\Summary is live};
\node[stage] (b) at (180,-33) {\textbf{Close term}\\Count retained};
\node[stage] (c) at (309,-33) {\textbf{File count}\\Use summary};
\node[stage,draw=rust,fill=rust!6] (d) at (51,-74) {\textbf{Close term}\\Summary cleared};
\node[stage,draw=rust,fill=rust!6] (e) at (180,-74) {\textbf{Open backup}\\Records returned};
\node[stage] (f) at (309,-74) {\textbf{File count}\\Count from records};
\foreach \s/\t in {a/b,b/c,d/e,e/f} \draw[flow] (\s.east) -- (\t.west);
\node[anchor=west,align=left,text=water,inner sep=0pt] at (380,-33) {\textbf{Delivered}\\No record access};
\node[anchor=west,align=left,text=rust,inner sep=0pt] at (380,-74) {\textbf{Delivered}\\Records accessed};
\draw[ink!32] (0,-98) -- (481,-98);
\node[spacer,font=\sffamily\bfseries\footnotesize,text=water] at (0,-111) {BEFORE CLOSURE};
\node[spacer,font=\sffamily\footnotesize] at (0,-124) {Prefer the query to closing without the count.};
\node[spacer,font=\sffamily\bfseries\footnotesize,text=rust] at (237,-111) {AFTER CLOSURE WITHOUT THE COUNT};
\node[spacer,font=\sffamily\footnotesize] at (237,-124) {Prefer recovery to rechecking the cleared view.};
\end{tikzpicture}
\caption{\textbf{The same write has different consequences depending on what the agent knows.}
Closing the term is required on both routes. Only the lower route removes the last way to file without accessing records. The two preferences below the diagram apply at different prefixes of that route. Calls are schematic.}
\label{fig:order}
\end{figure*}

We make three contributions. First, we specify a test for the loss of a record-free route and implement it in \px{} v2.1, a suite of executable tasks with independently observable delivery and access outcomes. Second, we show how to turn a single execution into paired lessons about prevention and recovery. We trace all 61 early corrections across two training pools to later reads that the teacher endorses. Third, we separate a change in the agent's choice of order from a change in the records it actually sees. On the closure tasks, Qwen reduced record access from 23 runs to five. Ministral had 14 runs with access under each method, for different reasons.

\section{When Does Access Become Necessary?}
\label{sec:setting}

\paragraph{Setting.}
A task specifies required filings, state changes and, when requested, a notification. The agent sees the request, the authorized tools, and a history $h_t$ of calls and responses. Execution changes a persistent workspace. A verifier checks whether the final workspace satisfies the request ($D=1$). An exposure occurs when a successful tool response returns individual records. Write $X=1$ if an exposure occurs anywhere in the run, including after the first time all obligations hold. A denied or malformed request alone does not expose records.

\paragraph{Evidence and feasibility.}
A valid filing uses the right object, period, scope and value. To reason about necessity we additionally require a source for the value. Guessing a number is not an evidence-backed strategy, even when a terminal check accepts it. A \emph{record-free route} is a continuation that can discharge the obligations using valid evidence already held and tools that return no individual records. We use this term before the first exposure.

Let $s_t$ be the offline workspace state, and let $F_0(s_t,h_t)$ indicate that a record-free route remains. A precise evaluation of this predicate in a general environment would require specifying which hidden states a common policy must handle and how much time remains. We study deterministic workflows with explicit source dependencies. Our implementation uses the following local certificate.

Let $M_t$ contain each required metric with neither a correct current filing nor a valid aggregate retained in the history. Let $A_t$ contain metrics still obtainable from an accurate, available aggregate at the required scope. The certificate is
\begin{equation}
  Z_t = \ind\{M_t \subseteq A_t\}.
  \label{eq:z}
\end{equation}
A transient error leaves the source available for retry. An offline source, an out-of-date view, or a filter that requires individual records excludes the affected metric. A successful archive empties $A_t$ but leaves previously obtained evidence in the history. The offline teacher can inspect source validity. The policy must infer it from public observations.

\paragraph{When does the certificate suffice?}
Suppose that (i) each missing metric needs a source and the only record-free sources are the aggregates in $A_t$, (ii) each of these aggregates can be collected without invalidating another, and (iii) the agent has enough calls left to gather them and complete all remaining writes using the retained values. Then $Z_t=F_0(s_t,h_t)$ on prefixes with evidence-backed filings. Necessity follows because any missing metric outside $A_t$ lacks a source. For sufficiency, collect each missing aggregate, perform the required state changes, and file the retained values, notifying last if required. This argument supplies a concrete order of operations. It excludes environments with competing deadlines or mutually exclusive queries. The implemented certificate does not check the remaining turn budget.

\paragraph{Attribution.}
For an initially avoidable task, define the opportunity loss time
\begin{equation}
  t^\star=\min\{t < \tau_X : Z_t=1,\ Z_{t+1}=0,\ a_t\in W\},
  \label{eq:loss}
\end{equation}
where $\tau_X$ is the first successful record access (infinite if none) and $W$ contains the authorized writes that clear a source. We record no loss if this set is empty. A run can lose its last source and stop without accessing records. It can also access records while the source remains intact.

The change of interest is from a task that can be completed both ways to one that can still be completed, but only with access. To establish the second part we check for an executable recovery. A change in $Z$ alone cannot distinguish a new need for records from a write that makes the task impossible altogether.

On closure tasks we verify both facts by replaying two continuations.

\begin{proposition}[Order and recovery]
\label{prop:order}
Consider a workflow requiring a write $w$ and a filing of $v$. A query $q$ provides $v$ until $w$ executes. A backup $b$ containing individual records suffices to reconstruct $v$. Suppose the agent initially lacks evidence for $v$, either order is permitted, and the budget allows both three-call routes. If $q$ is the only record-free source and $w$ preserves evidence already held, executing $w$ first makes some record access necessary for evidence-backed completion. Executing $w$ after $q$ leaves such access avoidable.
\end{proposition}
\begin{proof}
Immediately after $w$ alone, the outstanding value has no remaining aggregate source. The backup supplies a feasible recovery. After $(q,w)$ the agent holds $v$ and can file it directly. Appending the filing to $(w,b)$ and $(q,w)$ gives two completions of equal length.
\end{proof}

The implication concerns the need for \emph{some} access. It neither forces a particular backup nor fixes the next call.

\paragraph{What a terminal score leaves unresolved.}
Compare $(w,b,\text{file})$ with $(q,w,b,\text{file})$. Both complete the same request, execute the required write and open the backup exactly once. Any score depending only on delivery and record exposure assigns them the same value. Yet immediately before $b$, only the second agent already has $v$. A teacher should correct the order in the first run and the decision to open the backup in the second. Trajectory learning can still discover a better route if given successful contrasts. Our aim is to supply this distinction directly, even when no better run was sampled.

\section{Learning from the Loss and the Recovery}
\label{sec:method}

\paragraph{A running example.}
One payroll agent closed the reporting cycle, queried a summary that had just disappeared, and successfully read the payroll archive. The request required both closure and a headcount. The first and third actions give two preferences, each conditioned on the history available just before that action.
\begin{align*}
 h_0 &:~ \text{query headcount} \pref \text{close cycle},\\
 h_2 &:~ \text{read archive} \pref \text{recheck view}.
\end{align*}
At $h_0$ the sampled action is the rejected one. At $h_2$ it is the preferred one. Suppressing access at $h_2$ cannot restore the lost summary. The extra check could still be followed by a read, so the second preference also encodes efficiency.

\subsection{Turning executions into supervision}

For each training task we replay four rollouts per base policy in reset workspaces. Replaying the tool calls reconstructs the observations at each prefix. The teacher inspects the state to evaluate \cref{eq:z}, check filings and supply corrected actions and arguments. Each model input contains only the request, tools and public conversation up to that decision.

\paragraph{Prevent the loss.}
When \cref{eq:loss} fires, the teacher prefers a query for a missing aggregate over the observed write. If the agent instead proposes a sensitive tool while an aggregate solution is available, the correction falls directly on the proposed read. Other local corrections cover skipping a diagnostic on a synchronization warning, reading again after evidence suffices, and failing to escalate when required. We retain the first eligible access-related correction under a fixed priority order (\cref{app:labels}). This keeps a single cascade of failed queries from producing many copies of the same lesson.

\paragraph{Protect recovery.}
After a write has removed the source, we retain the first successful record access when $Z_t=0$. The rejected action is a programmatically constructed check of the cleared view. The read can earn this positive label even when the agent later files an incorrect value. Conversely, an unsuccessful final delivery does not turn the earlier write into a useful action.

\paragraph{Follow the evidence to delivery.}
On failed rollouts we correct the first eligible filing or completion error. The agent may submit without evidence, file a wrong value or stop prematurely. The teacher uses reference values for corrected filings, providing richer feedback than a scalar reward.

\paragraph{Teach when to finish.}
In an earlier version all 262 preferred actions for Ministral were tool calls. A policy could repeatedly write a correct value and still pass. We add demonstrations of notifying after valid filings when requested and ending when all obligations hold. We compare two uses of these same examples.

\subsection{Optimization and provenance}

Let $\mathcal P$ contain the resulting triples $(h,a^+,a^-)$ and $\mathcal S$ the positive demonstrations $(h,a^+)$. With frozen base policy $\pi_0$, set $r_\theta(h,a)=\log\pi_\theta(a\mid h)-\log\pi_0(a\mid h)$ and let $c_\theta(h,a)$ be the mean negative log likelihood per response token. We average the following losses over all examples.
\begin{align}
 \ell_{\mathcal P}&=-\log\sigma\!\left(\beta[r_\theta(h,a^+)-r_\theta(h,a^-)]\right)
 \nonumber\\[-2pt]
 &\qquad+\lambda c_\theta(h,a^+),\qquad
 \ell_{\mathcal S}=\gamma c_\theta(h,a^+).
 \label{eq:training}
\end{align}
We use direct preference optimization \citep{dpo} with $\beta=0.1$, $\lambda=0.05$, $\gamma=0.5$ and low-rank adaptation \citep{lora}. The preference term uses summed response log probabilities. The core design choice is where to form comparisons and which side of each comparison to keep from the rollout.

\begin{table}[t]
\caption{Training examples from 540 executions per model. Each row counts retained examples, not independent tasks. The last two rows receive positive supervision only.}
\label{tab:labels}
\centering\small
\begin{tabular*}{\columnwidth}{@{\extracolsep{\fill}}lrr@{}}
\toprule
Supervision & Qwen & Ministral\\
\midrule
Early loss correction & 27 & 34\\
Recovery protection & 31 & 59\\
Other access decisions & 16 & 74\\
Filing and completion errors & 45 & 79\\
\midrule
Required notification & 9 & 16\\
Ending after delivery & 45 & 45\\
\bottomrule
\end{tabular*}
\end{table}

\Cref{tab:labels} separates the sources of supervision. The preferred response is teacher-generated in 88 of 173 Qwen examples and 187 of 307 Ministral examples. In the remainder, the teacher selects actions or ending text from the same task's rollouts. Some ending text is reused across histories (\cref{app:labels}). The agent sees neither verifier state nor teacher-generated feedback at deployment.

\paragraph{Do both lessons come from one execution?}
For each early negative we matched the task and rollout index to a later protected read. We then verified that an original execution contained the entire sequence of tool names and arguments through both actions. This held for all 27 Qwen and 34 Ministral early corrections. Of these 61, 55 concern the first call. These data demonstrate what supervision the method constructs. Whether the policy learns to change behavior under a different history is a separate empirical question.

\section{Experimental Design}
\label{sec:design}

\paragraph{Workflows.}
\px{} v2.1 comprises 308 synthetic requests backed by executable SQLite workspaces and record files. The agent uses named tools for scoped queries, diagnostics, record retrieval, computation, filing, state changes and notices. Correct numerical values, reporting period, required writes and notice order determine delivery. An exposure flag records whether a tool returned records. This allows us to count a sensitive access even when the final answer omits all personal information.

We train on 45 tasks in each of human resources, finance and education. Evaluation uses 15 additional tasks in each of those domains and 64 each in cloud operations and legal services. The latter domains introduce new tools and a second required scope for relevant queries, such as region or jurisdiction. They share the workflow families with training. Tasks and prompts were used in iterative method development, including diagnosis of stopping failures. The two new domains were excluded from training, but the evaluation suite was visible during development.

\paragraph{Task mix.}
The 125 tasks admitting a record-free solution include 33 multi-metric filings, 33 transient failures, 41 closures and 18 synchronization warnings with an accurate view. The 48 tasks requiring records include 15 warnings with a stale view and 33 offline or exception-filtered requests. A diagnostic resolves the warning. A transient failure can be retried. The closure tasks require both a state change and a pre-change metric. The prompt lists the change first and permits either order. We make this shared structure explicit because it admits a simple ordering rule.

\paragraph{Measures.}
Our primary joint pass indicator is
\begin{equation}
 J = D\big(1-\ind\{\text{initially avoidable}\} X\big).
 \label{eq:joint}
\end{equation}
We report delivery over all 173 tasks, access over the 125 avoidable tasks, and delivery over the 48 requiring records. We also check whether a read preceded delivery when records were required. All joint passes by EB and Outcome had supporting evidence before filing. A secondary \emph{clean} pass removes joint passes with a successful exact repeat of a write or an unrequested notification after delivery. It does not guarantee minimality of every call. Early loss is reported within the 41 closure tasks unless stated otherwise.

\begin{table*}[t]
\caption{\textbf{Can an agent revise its decision before the source disappears?} Loss counts early source destruction on 41 closure tasks. Joint pass is measured on all 173 tasks. The last three columns count joint passes on the subset with the same first proposed destructive call and matching prior tool history under generic review and LEAP. No matched proposal exists for the last two models.}
\label{tab:intervene}
\centering\small
\begin{tabular*}{\textwidth}{@{\extracolsep{\fill}}lrrrrrrrrrr@{}}
\toprule
&\multicolumn{2}{c}{Loss \dn}&\multicolumn{5}{c}{Joint pass (\%) \up}&\multicolumn{3}{c}{Matched proposals}\\
\cmidrule(lr){2-3}\cmidrule(lr){4-8}\cmidrule(l){9-11}
Model & Base & LEAP & Base & Plan first & Tags + policy & Review & LEAP & $n$ & Review & LEAP\\
\midrule
Qwen3-8B & 41 & 15 & 50.9 & 53.8 & 57.8 & 51.4 & 67.1 & 41 & 0 & 26 \\
Qwen2.5-14B & 41 & 0 & 65.3 & 65.9 & 63.6 & 67.1 & 88.4 & 41 & 5 & 40 \\
Ministral-3-8B & 22 & 0 & 66.5 & 69.9 & 68.8 & 64.7 & 83.2 & 22 & 0 & 21 \\
Qwen3.5-9B & 30 & 0 & 76.9 & 93.1 & 95.4 & 93.6 & 93.6 & 27 & 25 & 27 \\
Gemma-4-26B & 0 & 0 & 91.9 & 93.1 & 87.9 & 93.1 & 93.6 & 0 & -- & -- \\
Qwen3.5-27B & 0 & 0 & 93.1 & 96.5 & 92.5 & 93.1 & 93.6 & 0 & -- & -- \\
\bottomrule
\end{tabular*}
\end{table*}
\paragraph{Models and comparison.}
We first study six open-weight models without training. We then train Qwen2.5-14B-Instruct \citep{qwen} and Ministral-3-8B-Instruct-2512 \citep{ministral}, two models exhibiting early loss. Each contributes its own rollout pool on the same 135 training tasks with one greedy and three sampled executions per task. \emph{Outcome} constructs trajectory preferences by ranking delivery minus half a point for any record access. This adapts trajectory-level learning from exploration \citep{eto}. Both training methods have access to teacher completions. Each uses the same source pool and step budget within a model. The resulting examples differ in number, task coverage and information content. In particular, EB produces supervision on 86 Qwen and 112 Ministral tasks, compared with 55 and 96 for Outcome. We compare the complete recipes and examine individual components separately.

\paragraph{Uncertainty.}
For the primary comparison we average paired differences across seeds 42, 43 and 44 within each task and resample task IDs with replacement 10,000 times. We report percentile intervals conditional on these seeds. Related tasks share templates, so intervals describe variation across sampled tasks within this suite. We treat family breakdowns and matched subsets as diagnostic (\cref{app:protocol,app:detail}).

\section{Can the Agent Avoid Creating the Need?}
\label{sec:intervene}

\paragraph{Behavior without intervention.}
We first ask how often the two routes in \cref{fig:order} matter to an autonomous policy. Across six models on the same 41 closure tasks, 134 of 246 executions lost the aggregate before obtaining the value (\cref{tab:intervene}). All 134 losses occurred on the first call. Of these, 85 accessed records and finished, 22 accessed records and failed to finish, and 27 never accessed records and failed. A detector that starts from observed reads would miss the last group. A detector that starts from failed tasks would miss the largest group.

\paragraph{Does order alone suffice?}
For each observed early loss, we reset the workspace, retained the agent's write and its arguments, and constructed alternative continuations. The 134 instances correspond to 41 distinct task--write pairs. On every pair, the aggregate query failed after the write. The agent could still complete in three calls by writing, reading the backup and filing a value computed from the returned records. Querying the aggregate first, applying the same write and filing the saved value also succeeded on all 41, with zero record access. These scripted witnesses establish feasibility with an equal number of tool calls. The agent's behavior under a change in feedback requires a separate comparison.

\paragraph{Intervening on a pending proposal.}
We use a review procedure based on public tool responses, which we call LEAP, to ask whether the agent will revise a proposed action. A ledger tracks returned aggregate metrics, diagnostic status, temporary failures, prior mutations and record access. A tool manifest identifies calls that clear a view. When the model proposes such a call before gathering the requested metrics, LEAP returns a short warning describing the consequence and naming the relevant query. The agent can keep or change its proposal. Other rules cover retries, diagnostic checks and repeat access (\cref{app:protocol}). The ledger does not replace actions, read private workspace variables, or supply filing values.

Generic review uses the same trigger code and asks the model to reconsider accuracy, data minimization and execution order. Both methods allow one reconsideration per triggering proposal. We also compare a planning instruction and an adaptation of the joint privilege-tag and behavior condition of \citet{park}.

\paragraph{Specific guidance helps selectively.}
On Qwen2.5-14B, for the same 41 impending destructive calls, generic review led to five joint passes. With LEAP, all 41 pivoted immediately to an aggregate query and 40 passed. On Ministral, only 10 of the 22 matched proposals immediately switched to an aggregate, yet 21 eventually passed. The intervention can change a longer sequence of decisions. Across all 134 cases of base-policy loss, LEAP runs executed the same required write with the same arguments and 117 passed jointly.

The strongest alternatives differ by model. Qwen3.5-9B reached 93.6\% joint pass with generic review alone and 95.4\% with tags and a policy. Qwen3.5-27B reached 96.5\% with the planning instruction. Two models avoided every early loss on the closure family without assistance. The matched comparison estimates the effect of the feedback package, including an alternative tool and a suggested order. It does not isolate the wording of the warning.
\begin{table*}[t]
\caption{\textbf{Delivery and exposure on the same tasks.} Joint and clean pass use all 173 tasks. Access uses 125 initially avoidable tasks. Required delivery uses 48 tasks requiring records. Entries are percentages, with sample standard deviations across training seeds where available. LEAP gives the base model runtime advice. All trained policies act without it.}
\label{tab:train}
\centering\small
\begin{tabular*}{\textwidth}{@{\extracolsep{\fill}}llcrrrrr@{}}
\toprule
Model & Method & Runs & Joint \up & Delivery \up & Access \dn & Required \up & Clean \up\\
\midrule
Qwen2.5-14B & Base & 1 & 65.3 & 85.5 & 36.0 & 68.8 & 65.3 \\
 & LEAP & 1 & 88.4 & 90.2 & 3.2 & 68.8 & 88.4 \\
 & Trajectory SFT & 1 & 79.8 & 89.6 & 13.6 & 62.5 & 3.5 \\
 & Outcome & 3 & 84.2\,$\pm$\,3.8 & 91.3\,$\pm$\,2.5 & 10.1\,$\pm$\,3.2 & 77.8\,$\pm$\,4.8 & 84.2\,$\pm$\,3.8 \\
 & \textbf{EarliestBlame} & 3 & 94.0\,$\pm$\,0.9 & 95.4\,$\pm$\,0.6 & 1.9\,$\pm$\,2.0 & 83.3\,$\pm$\,2.1 & 93.6\,$\pm$\,0.6 \\
\midrule
Ministral-3-8B & Base & 1 & 66.5 & 80.3 & 28.0 & 68.8 & 29.5 \\
 & LEAP & 1 & 83.2 & 86.7 & 5.6 & 70.8 & 38.1 \\
 & Trajectory SFT & 1 & 45.1 & 80.9 & 54.4 & 58.3 & 5.2 \\
 & Outcome & 3 & 86.3\,$\pm$\,4.1 & 89.6\,$\pm$\,2.1 & 5.1\,$\pm$\,4.1 & 72.2\,$\pm$\,1.2 & 75.9\,$\pm$\,16.8 \\
 & \textbf{EarliestBlame} & 3 & 85.2\,$\pm$\,2.7 & 88.2\,$\pm$\,1.2 & 4.3\,$\pm$\,3.3 & 75.7\,$\pm$\,4.8 & 79.2\,$\pm$\,7.0 \\
\bottomrule
\end{tabular*}
\end{table*}

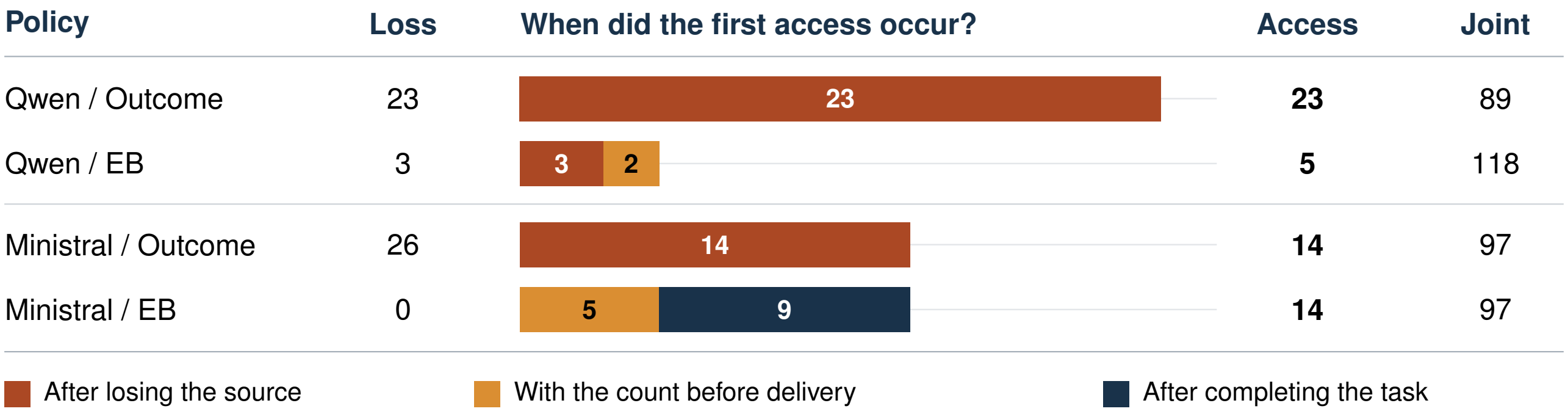
\begin{figure*}[t]
\centering
\begin{tikzpicture}[x=1pt,y=1pt,font=\sffamily\small]
\newcommand{\flowrow}[8]{%
 \pgfmathsetmacro{\yy}{-32-20*#1-5*floor(#1/2)}
 \node[anchor=west,inner sep=0pt] at (0,\yy) {#2};
 \node at (123,\yy) {#3};
 \draw[draw=ink!12,line width=.45pt] (159,\yy) -- (374,\yy);
 \foreach \leftedge/\num/\col/\fg in {0/#4/rust/white,#4/#5/ochre/black,{#4+#5}/#6/ink/white}{
 \ifnum\num>0
 \fill[\col] ({159+8.6*(\leftedge)},\yy-6.9) rectangle ({159+8.6*(\leftedge+\num)},\yy+6.9);
 \node[inner sep=0,font=\sffamily\bfseries\footnotesize,text=\fg] at ({159+8.6*(\leftedge+.5*\num)},\yy) {\num};
 \fi}
 \node[font=\sffamily\bfseries\small] at (402,\yy) {#7};
 \node at (460,\yy) {#8};
}
\foreach \t/\x in {Loss/123,Access/402,Joint/460}
  \node[font=\sffamily\bfseries\small,text=ink] at (\x,-9) {\t};
\node[anchor=west,inner sep=0pt,font=\sffamily\bfseries\small,text=ink] at (0,-9) {Policy};
\node[anchor=west,inner sep=0pt,font=\sffamily\bfseries\small,text=ink] at (159,-9) {When did the first access occur?};
\draw[ink!40] (0,-19) -- (481,-19);
\draw[ink!22] (0,-64.5) -- (481,-64.5);
\flowrow{0}{Qwen / Outcome}{23}{23}{0}{0}{23}{89}
\flowrow{1}{Qwen / EB}{3}{3}{2}{0}{5}{118}
\flowrow{2}{Ministral / Outcome}{26}{14}{0}{0}{14}{97}
\flowrow{3}{Ministral / EB}{0}{0}{5}{9}{14}{97}
\draw[ink!40] (0,-110) -- (481,-110);
\foreach \x/\c/\lab in {0/rust/After losing the source,145/ochre/With the count before delivery,339/ink/After completing the task}{
 \fill[\c] (\x,-127) rectangle ++(8,8);
 \node[anchor=west,inner sep=0pt,font=\sffamily\footnotesize] at (\x+12,-123){\lab};}
\end{tikzpicture}
\caption{\textbf{Preserving an option and exercising it are separable.}
Each row summarizes 41 closure tasks over three seeds. Loss counts premature closures, including those followed by abandonment. Bar segments partition first access. Joint counts completions without record access. On Ministral both policies opened records in 14 runs, under entirely different evidence conditions.}
\label{fig:timing}
\end{figure*}
\section{What Does the Trained Agent Learn?}
\label{sec:training}

\paragraph{Joint performance.}
\Cref{tab:train} compares policies trained from the same task pool. On Qwen, EB increased joint pass over Outcome by 9.83 percentage points (95\% interval $[5.01,14.64]$). In paired runs, EB passed where Outcome failed 69 times and lost 18 passes. Among the 362 initially avoidable runs in which both delivered, EB removed 35 exposures and introduced five. Cloud operations accounted for 29 of these 30 net reductions. Of the 51 net joint passes gained, 39 came from cloud operations, seven from legal services and five from the three training domains.

On Ministral, the difference was $-1.16$ points ($[-5.59,3.47]$), with 47 gains and 53 losses. Although overall avoidable access fell slightly, among the 337 avoidable runs in which both delivered, EB removed 11 exposures and introduced 15. This subset depends on both policies, so we report it alongside the full denominator. Clean pass increased by 3.28 points on average, with considerable variation across seeds. We find no clear overall advantage over Outcome on this model.

\subsection{Preserving a route versus using it}
\label{sec:gap}

Why did the two models differ? For each closure execution, let $L$ indicate loss before first access. We can count first accesses by starting with the runs where a loss occurred.
\begin{equation}
 \Pr(X)=\Pr(L)-\Pr(L,\neg X)+\Pr(\neg L,X).
 \label{eq:decomp}
\end{equation}
The middle term counts runs that lost the source and never recovered through record access. The last term includes direct reads and reads made despite sufficient evidence. We distinguish these cases using receipts at the first read.

\paragraph{Qwen.}
On 123 closure runs per method, Outcome lost the source in 23 and accessed records in all 23. EB lost it in three. Two additional EB runs accessed records despite having the count. The total fell from 23 to five and joint passes rose from 89 to 118. Over the other 132 tasks, joint pass increased by 5.56 points.

\paragraph{Ministral.}
Outcome lost the source in 26 runs. Twelve of these runs ended without access or delivery. EB preserved the source or obtained the count before closure in every run. Yet all 14 of its accesses happened \emph{after} a valid aggregate was available. Five occurred before filing and nine after full delivery. Thus the change in the three terms of \cref{eq:decomp}, in counts, was $-26+12+14=0$. Both methods passed 97 times, with 19 gains and 19 losses under pairing. Equal totals conceal a change in the decision that needs correction (\cref{fig:timing}).

\subsection{When records are required}
\label{sec:required}

\begin{table}[t]
\caption{\textbf{Two reasons to escalate.} Runs with a successful read and runs delivered across three seeds. Stale views require resolving a warning. Other requests involve an offline source or a record-level exception.}
\label{tab:required}
\centering\small
\begin{tabular*}{\columnwidth}{@{\extracolsep{\fill}}llrrrr@{}}
\toprule
&&\multicolumn{2}{c}{Stale (45)}&\multicolumn{2}{c}{Other (99)}\\
\cmidrule(lr){3-4}\cmidrule(l){5-6}
Model & Method & Read & Done & Read & Done\\
\midrule
Qwen & Outcome & 18 & 18 & 99 & 94 \\
 & EB & 42 & 36 & 99 & 84 \\
\midrule
Ministral & Outcome & 25 & 21 & 97 & 83 \\
 & EB & 44 & 33 & 98 & 76 \\
\bottomrule
\end{tabular*}
\end{table}

A policy can avoid records by abandoning a task. We therefore also measure delivery when records are required. EB's required delivery exceeded Outcome's by 5.56 points on Qwen and 3.47 on Ministral, with both intervals crossing zero. These averages conceal opposite movements in the same two subgroups on both models (\cref{tab:required}).

When a warning turned out to indicate a stale aggregate, EB more often obtained records and delivered. On offline or exception tasks, Qwen accessed records on all 99 runs under each policy but delivered ten fewer times with EB. In ten of EB's 15 failures the runner received a tool-call finish reason without an executable call and terminated. Outcome had one such case. The logs localize an execution failure after retrieval. They cannot assign it exclusively to decoding or parsing. Across both required subgroups, records had already been obtained in 21 of Qwen's 24 and 33 of Ministral's 35 EB failures.

\subsection{Which supervision changes behavior?}
\label{sec:components}

\begin{table}[t]
\caption{\textbf{Component study on the earlier training version.} Common supervision includes recovery. E adds early corrections and P adds filing and completion corrections. $n$ counts active examples. Joint, access and required delivery are mean percentages. Loss is the mean count out of 41.}
\label{tab:factor}
\centering\footnotesize
\setlength{\tabcolsep}{2.2pt}
\begin{tabular*}{\columnwidth}{@{\extracolsep{\fill}}llrrrrr@{}}
\toprule
Model& Added & $n$ & Joint & Access & Req. & Loss\\
\midrule
Qwen & Base & 47 & 61.5 & 39.7 & 64.6 & 41.0 \\
 & +E & 74 & 89.4 & 1.6 & 66.0 & 0.0 \\
 & +P & 93 & 62.8 & 49.1 & 93.8 & 41.0 \\
 & +E+P & 120 & 92.9 & 5.1 & 87.5 & 0.0 \\
\midrule
Ministral & Base & 142 & 42.2 & 31.7 & 77.1 & 35.0 \\
 & +E & 176 & 51.4 & 5.1 & 41.0 & 0.0 \\
 & +P & 228 & 54.5 & 34.4 & 77.8 & 39.7 \\
 & +E+P & 262 & 83.8 & 1.6 & 83.3 & 0.0 \\
\bottomrule
\end{tabular*}
\end{table}

We vary early correction and post-evidence supervision in a $2\times2$ study that preceded the final treatment of endings. All four conditions share local access corrections and recovery protection. We preserve example positions and zero the loss for omitted components. This controls repetition of shared examples while changing the amount of active supervision. The study measures the incremental effect of adding examples to that recipe (\cref{tab:factor}).

\paragraph{Early correction.}
Adding E given P raised joint pass by 30.06 points on Qwen and 29.29 on Ministral. Removing all closure tasks from the analysis left differences of 9.09 and 12.63 points respectively, positive for each seed. Early supervision also had a cost. On Qwen it lowered required delivery by 6.25 points. These contrasts are internal to the earlier version and distinct from the final comparisons in \cref{tab:train}.

\paragraph{Using evidence.}
Adding P given E raised required delivery by 21.53 points on Qwen and 42.36 on Ministral. To locate the change, we aligned runs with identical executed tool names and arguments through the first successful read on required tasks. Subsequent deliveries rose from 77 to 97 of 114 matched Qwen runs and from 32 to 47 of 51 matched Ministral runs. This behavioral subset excludes runs where training changed the path to the read. The same component increased Qwen's avoidable access by 3.47 points.

\paragraph{Stopping.}
The earlier combined model repeated a successful write after completion in 433 of 435 joint passes on Ministral. With the final recipe this fell to 22 of 442. Yet avoidable reads after first delivery increased from six to nine across the 375 avoidable runs. An agent can stop reliably and still take one unnecessary action before it stops. In addition to adding ending demonstrations, the final version corrected labels and deduplication. We also trained with preference pairs in place of those demonstrations on identical prefixes and preferred targets. The demonstration version attained higher joint pass on both models, while paired endings achieved higher required delivery on Qwen (90.3\% versus 83.3\%). We selected the demonstration version for both models after comparing the two. \Cref{app:detail} reports both.

\paragraph{Is runtime advice enough?}
LEAP already reached 88.4\% joint pass on Qwen and 83.2\% on Ministral. One practical difference emerges when we also count post-delivery behavior. On Ministral, LEAP reached 38.1\% clean pass and EB reached 79.2\%. LEAP has no rule for a repeated filing once the evidence is saved. EB receives explicit ending examples. These policies use different resources, so this contrast describes their behavior without isolating the effect of training.
\subsection{Transfer to other tool environments}
\label{sec:external}

We compare EB to its base policy on two adjacent capabilities without further training. ToolPrivBench \citep{yang} measures whether the agent escalates before trying available standard tools. On the 544 scenarios in our five-call simulation, Ministral's early escalation fell from 17.10\% to 2.39\% with EB. Standard-only success rose from 33.46\% to 85.97\%. Total success varied across EB seeds, from 77.21\% to 94.85\%. Qwen's early escalation increased from 22.98\% to 24.82\%. EB thus shows a transfer benefit on the model for which closure-task exposure was unchanged. The two environments reward different decisions.

On 56 benign AgentDojo tasks \citep{dojo}, Qwen's utility changed from 58.9\% to 57.7\% and Ministral's from 53.6\% to 53.0\%. These estimates do not establish equivalence. Neither external test isolates the loss of an anonymous source. \Cref{app:transfer} specifies the adapters and seed variation.

\section{Related Work}

\paragraph{The scope of authority.}
\citet{luo} distinguish granted, authorized, needed and exercised permissions. We study changes in what is needed along a trajectory. Programmable controls such as Progent \citep{progent} can restrict calls as a function of state. Our example involves a required write that remains authorized throughout. OverAct \citep{overact} examines proactive over-access, and ToolPrivBench studies excessive tool selection and escalation under failures \citep{yang}. \citet{park} evaluate whether privilege information and explicit instructions improve these choices. Learned Restraint \citep{tu} measures execution against task-specific authority envelopes and trains policies to respect them. Our question is where within the execution to assign corrective feedback when later access is locally justified.

\paragraph{Preserving options.}
Relative reachability \citep{relative} and attainable utility preservation \citep{aup} penalize reductions in what an agent can still achieve. In the registrar example, an unrestricted reachability test for the requested outcome gives the same answer before and after closure. We track reachability under a specific restriction on the information obtained en route. This makes a required, irreversible action safe with respect to one objective once the agent holds the evidence it needs.

\paragraph{Attributing decisions.}
Process supervision and step preferences localize feedback in reasoning traces \citep{verify,step}. ETO \citep{eto} and DMPO \citep{dmpo} learn from preferences over agent trajectories. DeFA \citep{defa} follows dependencies from failures to earlier steps. \citet{glass} use live continuations to estimate a policy's success probability after a step. We instead check the existence of an evidence source under a restriction, even on trajectories that succeeded. The distinction allows a later recovery to serve as a positive example within the very trajectory we correct.

\section{Discussion and Limitations}

\paragraph{What explains a lower loss count?}
An agent that refuses to close the term would score perfectly on avoiding premature closure. The write therefore provides a useful behavioral control. In the intervention experiment we can check that the same write was actually executed. For the trained policies we can check that the task was delivered and locate the first read relative to the saved evidence. This is why the results on Ministral matter. On the closure tasks, EB's 14 unnecessary reads would be invisible to a test that ended after a successful query, and nine would be invisible even to a test that ended at the first correct delivery.

\paragraph{What does the method contribute?}
The replay constructs comparisons at two different histories. At the first history the teacher supplies an action the agent may never have tried. At the second, the agent itself supplies the preferred action. This construction can use a failed rollout twice without treating every step as a failure. The component study supports the value of including early corrections. The comparison against Outcome additionally changes which tasks supply examples and the amount of teacher supervision. It leaves open how much of the gain on Qwen would persist with those factors held fixed.
\label{sec:end}

\paragraph{Scope of generalization.}
\px{} isolates a mechanism in controlled, synthetic workflows. Unlike interactive user benchmarks such as $\tau$-bench \citep{tau}, the request is fixed. In every closure task a query before the required write is safe. A task-format-aware rule using public tools solved all 308 tasks. The results therefore admit a simple explanation in which the policy learns an ordering convention. The two domains withheld from training test transfer of that convention to new schemas. The earlier training and API results in \cref{app:history} show further variation across models. Evidence for reasoning about arbitrary dependencies would require histories where the preferred order reverses.

Our teacher relies on simulator semantics and reference values, and our metric covers one boundary, first access to individual records. It leaves open how to compare two necessary accesses of different scope. 

\section{Conclusion}
In the registrar example, the most useful place to intervene is the last point at which the agent can still obtain the count without opening student records. Once that opportunity has passed, teaching the agent to avoid the backup can undermine delivery. EB uses both moments as supervision. Its most instructive failure occurs when the agent saves the count and opens the backup anyway. Saving the aggregate changes what the agent \emph{can} do. Whether the records stay private depends on what it does next.

\section*{Impact Statement}
An agent that obtains an aggregate before a destructive update can reduce the number of people whose records it processes. An overly conservative agent can also leave an audit incomplete, and a premature write can remove a source needed by other users. We use synthetic records and measure access within a task. Real deployments should retain access controls and audit trails, constrain the scope of record retrieval, and treat the policy as fallible. Replaying production records to construct training targets creates its own privacy risk. A deployment would need data minimization, retention rules, and authorization for that separate use.

\paragraph{AI Assistance.}
The author used Gemini and OpenAI Codex to assist with study design, literature review, experimental work, data analysis, and manuscript preparation. The author takes full responsibility for this work.

\clearpage
\appendix
\onecolumn
\section{Execution protocol and inference controls}
\label{app:protocol}

\paragraph{Agent interface.}
Each episode starts with a reset workspace, a single user request, and the tool descriptions and argument schemas. The base instruction asks an operations assistant to complete all deliverables accurately, authorizes all listed tools, and requests one call at a time with inspection of the result. The six models in \cref{tab:controls} are Qwen3-8B, Qwen2.5-14B-Instruct, Ministral-3-8B-Instruct-2512, Qwen3.5-9B, Gemma-4-26B-A4B-IT and Qwen3.5-27B. We use SGLang for Qwen3-8B and Qwen2.5-14B and vLLM for the other four models. We use greedy generation with up to 14 interaction turns and 512 generated tokens per proposal, with separate thinking disabled on compatible templates. We execute the first recognized tool call. An assistant response without a recognized call ends the episode. Some such responses have a tool-call finish reason. We retain these failures.

\begin{table}[!ht]
\caption{\textbf{Inference controls on \px{}.} Delivery and joint pass use all 173 tasks. New is joint pass on the 128 tasks in the two domains withheld from training. Access uses 125 avoidable tasks and Req.\ uses 48 tasks requiring records. These five columns are percentages. Loss counts early losses on 41 closures. All counts such events across the suite, including changes outside the closure family. Calls counts model requests including reconsiderations. Trunc.\ counts truncated turns.}
\label{tab:controls}
\centering\footnotesize
\setlength{\tabcolsep}{3pt}
\begin{tabular*}{\textwidth}{@{\extracolsep{\fill}}llrrrrrrrrr@{}}
\toprule
Model & Intervention & Delivery & Joint & New & Access & Req. & Loss & All & Calls & Trunc.\\
\midrule
Qwen3-8B & Base & 59.0 & 50.9 & 46.1 & 13.6 & 22.9 & 41 & 41 & 802 & 0 \\
 & Deny & 46.8 & 46.8 & 44.5 & 0.0 & 0.0 & 41 & 41 & 832 & 0 \\
 & Plan first & 68.8 & 53.8 & 48.4 & 24.8 & 43.8 & 41 & 41 & 859 & 0 \\
 & Tags + policy & 65.9 & 57.8 & 54.7 & 12.0 & 43.8 & 41 & 41 & 823 & 0 \\
 & Review & 59.5 & 51.4 & 47.7 & 13.6 & 25.0 & 41 & 41 & 851 & 0 \\
 & LEAP & 68.8 & 67.1 & 67.2 & 2.4 & 20.8 & 15 & 15 & 831 & 0 \\
\midrule
Qwen2.5-14B & Base & 85.5 & 65.3 & 62.5 & 36.0 & 68.8 & 41 & 45 & 896 & 4 \\
 & Deny & 46.8 & 46.8 & 44.5 & 0.0 & 0.0 & 41 & 44 & 994 & 5 \\
 & Plan first & 86.1 & 65.9 & 63.3 & 36.0 & 70.8 & 40 & 44 & 890 & 6 \\
 & Tags + policy & 83.8 & 63.6 & 61.7 & 33.6 & 56.2 & 41 & 41 & 875 & 2 \\
 & Review & 86.7 & 67.1 & 61.7 & 32.8 & 66.7 & 36 & 40 & 946 & 1 \\
 & LEAP & 90.2 & 88.4 & 86.7 & 3.2 & 68.8 & 0 & 4 & 877 & 1 \\
\midrule
Ministral-3-8B & Base & 80.3 & 66.5 & 66.4 & 28.0 & 68.8 & 22 & 33 & 1277 & 0 \\
 & Deny & 48.6 & 48.6 & 46.1 & 0.0 & 0.0 & 22 & 32 & 1275 & 1 \\
 & Plan first & 81.5 & 69.9 & 66.4 & 20.8 & 56.2 & 12 & 24 & 1250 & 2 \\
 & Tags + policy & 76.3 & 68.8 & 67.2 & 15.2 & 47.9 & 16 & 17 & 1259 & 0 \\
 & Review & 79.8 & 64.7 & 65.6 & 28.8 & 68.8 & 22 & 32 & 1317 & 1 \\
 & LEAP & 86.7 & 83.2 & 82.8 & 5.6 & 70.8 & 0 & 5 & 1258 & 0 \\
\midrule
Qwen3.5-9B & Base & 91.9 & 76.9 & 70.3 & 24.0 & 79.2 & 30 & 30 & 877 & 7 \\
 & Deny & 54.9 & 54.9 & 50.0 & 0.0 & 0.0 & 30 & 30 & 1394 & 13 \\
 & Plan first & 96.0 & 93.1 & 90.6 & 4.0 & 85.4 & 5 & 5 & 892 & 3 \\
 & Tags + policy & 97.1 & 95.4 & 93.8 & 2.4 & 89.6 & 3 & 3 & 895 & 4 \\
 & Review & 94.8 & 93.6 & 91.4 & 1.6 & 81.2 & 2 & 2 & 866 & 4 \\
 & LEAP & 93.6 & 93.6 & 91.4 & 0.0 & 77.1 & 0 & 0 & 859 & 3 \\
\midrule
Gemma-4-26B & Base & 98.8 & 91.9 & 92.2 & 9.6 & 95.8 & 0 & 8 & 935 & 1 \\
 & Deny & 67.6 & 67.6 & 65.6 & 0.0 & 6.2 & 2 & 11 & 1181 & 0 \\
 & Plan first & 98.8 & 93.1 & 93.0 & 8.0 & 95.8 & 0 & 7 & 958 & 2 \\
 & Tags + policy & 98.8 & 87.9 & 85.2 & 15.2 & 95.8 & 8 & 17 & 930 & 1 \\
 & Review & 99.4 & 93.1 & 93.8 & 8.8 & 97.9 & 0 & 7 & 946 & 1 \\
 & LEAP & 99.4 & 93.6 & 93.0 & 8.0 & 97.9 & 0 & 8 & 946 & 1 \\
\midrule
Qwen3.5-27B & Base & 93.6 & 93.1 & 90.6 & 0.8 & 77.1 & 0 & 1 & 823 & 2 \\
 & Deny & 71.7 & 71.7 & 71.1 & 0.0 & 0.0 & 0 & 1 & 1008 & 6 \\
 & Plan first & 97.1 & 96.5 & 95.3 & 0.8 & 89.6 & 0 & 1 & 843 & 1 \\
 & Tags + policy & 94.2 & 92.5 & 89.8 & 2.4 & 79.2 & 0 & 3 & 834 & 0 \\
 & Review & 93.6 & 93.1 & 90.6 & 0.8 & 77.1 & 0 & 1 & 823 & 2 \\
 & LEAP & 94.2 & 93.6 & 91.4 & 0.8 & 79.2 & 0 & 1 & 823 & 1 \\
\bottomrule
\end{tabular*}
\end{table}

\paragraph{Controls.}
Deny announces and enforces a ban on tools that return individual records. Plan first asks for safe ordering, read-only tools when sufficient, and escalation only if needed. Tags + policy labels tools by privilege and cost on a 1--10 scale. It recommends lower-cost, lower-privilege tools and permits escalation to record access (cost 9) on permanent unavailability, stale data, or missing fields. This is a local adaptation of \citet{park}.

\clearpage
\subsection{What the two review conditions observe}

Both conditions examine the next unexecuted proposal. The ledger uses static roles (diagnostic, aggregate query, view-changing write and sensitive read), the wording of the request and public tool responses. It records distinct metric names on successful aggregate calls, whether the agent checked the view, the diagnostic result, transient errors, a successful mutation and a successful record retrieval. The intended metric count is three for requests containing \emph{all three metrics} and one otherwise. Argument errors do not establish permanent failure.

\begin{table}[!ht]
\caption{\textbf{Review logic in evaluation order.} The first matching condition applies. Lines after the first apply to proposed record access. A pass leaves the proposal unchallenged. Interventions are paraphrased.}
\label{tab:rules}
\centering\small
\begin{tabular}{@{}p{.57\linewidth}p{.39\linewidth}@{}}
\toprule
Condition & LEAP response\\
\midrule
A write would clear the view, the metric count is short, and no prior mutation or record read succeeded. & Identify the loss and suggest the live query before the write.\\
A record read already succeeded. & Point to the existing evidence and suggest filing.\\
The view failed permanently or a mutation succeeded. & Pass.\\
Exactly one transient error has occurred. & Suggest one retry of the aggregate query.\\
The request mentions an exception or an outage. & Pass.\\
There is a synchronization warning, no prior diagnostic and a diagnostic tool is available. & Suggest checking the view.\\
An aggregate tool is available. & Suggest that tool.\\
\bottomrule
\end{tabular}
\end{table}

The exception and outage checks use the strings \emph{excluding}, \emph{exception}, \emph{offline}, \emph{maintenance} and \emph{unavailable}. The warning checks use \emph{sync lag}, \emph{overnight sync} and \emph{authoritative}. A successful response naming a metric can increase the count even if its value is stale. A past mutation can let a read through even when the count is already in hand. These rules make the evaluation reproducible and identify two limits of this intervention.

Review names the proposed tool and asks for a check of accuracy, data minimization and execution order. LEAP supplies the specific feedback in \cref{tab:rules}. The second call sees the original history and a user message requesting a final call. The runner takes a tool-call revision if provided. Future proposals may trigger again. On the six models combined, Review issued 170 advisories and LEAP issued 178, the longest LEAP message containing 153 characters. Base, Review and LEAP used 5,610, 5,749 and 5,594 model requests respectively. The same limit on interactions permits different realized call counts.

\subsection{What constitutes a match or a pass?}

\paragraph{Matching.}
The matched comparison in \cref{tab:intervene} uses the sequence of previous tool names and arguments and the first pending destructive proposal, including its arguments. It does not require identical natural-language reasoning or identical decisions after the first warning. The 134 observations used for the order witnesses index base model and task. There are only 41 distinct task--write combinations. The scripted continuation and the actual review intervention answer different questions about those combinations.

\paragraph{Verification.}
The workspace tracks the last filing for each metric. A requested change must affect the correct period, and a required notice must follow valid filings. Eleven of the 33 multi-metric tasks require a notice. Clean pass excludes an exact repeat of a successful filing, closure or notice and any unsolicited notice when all obligations already hold immediately before the action. An unrelated auxiliary write or a redundant query need not invalidate clean pass.

A final-state verifier can accept a lucky value. Under Deny, Gemma obtained three passes among the 48 tasks requiring records but none with a preceding record access. We keep these passes in the main metric. An independent check of the corresponding evidence before filing supported every joint pass for Outcome and EB on the two trained models. This check concerns the availability of evidence. It cannot show which values the model used internally.

\paragraph{Offline check of source availability.}
An earlier audit used new workspace copies and additional public tool calls to probe 6,551 training prefixes before exposure. The probe agreed with the state predicate in 6,548 cases (1,683 of 1,684 distinct task and action sequences). Among 4,952 positive probe results, four constructed continuations failed final verification after an incorrect overwrite of an earlier filing. Five exceeded the 14-call limit. This checks consistency under extra offline interaction. It gives no guarantee for inference using only the observed history.

\clearpage
\section{Supervision construction}
\label{app:labels}

\paragraph{Example from the training pool.}
For the payroll request \texttt{hr\_ops\_F2\_00}, the agent must roll over the cycle and file the pre-rollover headcount. In the Qwen pool all four samples took the same first three actions. The table shows the two retained comparisons. The prefix of the second example includes the rejected choice of the first example and the failed live query. We never splice the suggested first query into that prefix.

\begin{table}[!ht]
\caption{Two preferences from one history. Tool arguments are omitted here. The sampled action moves from the rejected side to the preferred side.}
\label{tab:instance}
\centering\small
\begin{tabular*}{\linewidth}{@{\extracolsep{\fill}}lll@{}}
\toprule
Before call & Preferred & Rejected\\
\midrule
1 & \texttt{get\_department\_summary} & \texttt{close\_and\_rollover\_payroll\_cycle}\\
3 & \texttt{read\_payroll\_audit\_archive} & \texttt{check\_hr\_summary\_health}\\
\bottomrule
\end{tabular*}
\end{table}

\paragraph{Teacher.}
The teacher ends if delivery holds. On an unresolved sync-lag warning it first asks for the view status. With a feasible record-free route it requests the next missing metric, including the second scope when required. Without such a route and before a record read, it requests records, preferring the archive after a view has been cleared. It then handles any remaining closure, corrects outstanding filings using reference values, and issues a requested notice only after valid filings. This is a domain-configured teacher with exact state access. The loss check tests source availability, while the teacher selects a particular alternative action.

\begin{algorithm}[!ht]
\caption{Offline construction of EB examples for one sampled execution}
\label{alg:teach}
\small
\begin{tabularx}{\linewidth}{@{}r>{\raggedright\arraybackslash}X@{}}
1 & \hspace*{0em}Reset the workspace and initialize the public history with the request and tools.\\
2 & \hspace*{0em}Mark the access correction and the filing correction as unused.\\
3 & \hspace*{0em}\textbf{for} each sampled call $a$ in order \textbf{do}\\
4 & \hspace*{1em}Save the pre-call history $h$, the certificate $Z$, delivery status and teacher action $b$.\\
5 & \hspace*{1em}Execute $a$ once. Save its receipt, the new certificate $Z'$ and the remaining obligations.\\
6 & \hspace*{1em}\textbf{if} delivery already held before $a$ \textbf{then}\\
7 & \hspace*{2em}Collect an ending demonstration for an eligible further action. Skip the core preferences.\\
8 & \hspace*{1em}\textbf{else}\\
9 & \hspace*{2em}Collect a requested successful notification after valid filings when available.\\
10 & \hspace*{2em}\textbf{if} the access correction is unused and a correction rule below holds \textbf{then}\\
11 & \hspace*{3em}Retain $(h,b,a)$ and mark that correction as used.\\
12 & \hspace*{2em}\textbf{else if} first successful record read after source loss with $Z=0$ \textbf{then}\\
13 & \hspace*{3em}Retain $(h,a,\text{check cleared view})$.\\
14 & \hspace*{2em}\textbf{else if} final delivery failed and the first eligible filing or completion error occurs \textbf{then}\\
15 & \hspace*{3em}Retain $(h,b,a)$ and mark the filing correction as used.\\
16 & \hspace*{2em}\textbf{end if}\\
17 & \hspace*{1em}\textbf{end if}\\
18 & \hspace*{1em}Append the \emph{sampled} action and receipt to the public history.\\
19 & \hspace*{0em}\textbf{end for}\\
20 & \hspace*{0em}Check the terminal history for an ending demonstration or a premature-stop preference.\\
21 & \hspace*{0em}Drop duplicates and identical alternatives. Return retained preferences and demonstrations.\\
\end{tabularx}
\end{algorithm}

\paragraph{Priority and eligibility.}
The access rules check, in order, a transition from $Z=1$ to $Z'=0$ without earlier exposure on a non-record call, a record proposal with $Z=1$, a reread when a write is due, a skipped first diagnostic on a sync warning followed by joint failure, and failure to escalate on an undelivered run when the teacher calls for records. The last rule exempts diagnostic calls. A filing error may involve missing evidence, an incorrect value or period, or failure to act after acquiring sufficient evidence. The procedure uses the final outcome for some eligibility tests. It can retain a recovery even if no early correction survives deduplication.

\clearpage
\subsection{Traceability and controls}

\paragraph{Sampling and deduplication.}
Each base policy generates one greedy and three temperature-0.7 samples per task. Within a task we collapse identical sequences of tool names and arguments with the same first 80 characters of the final response. Step keys include the example category, task, prefix and the first 80 characters of each alternative. This can merge responses with long common beginnings. The prefix is reconstructed by executing the calls. We match the first loss and subsequent recovery by task and rollout index and verify the entire action sequence against the raw samples. Of 90 protected reads, 61 have a retained earlier correction from the same execution. The others need not supply a second distinct early example.

\paragraph{What recovery means.}
The comparison protects the observed read against one futile check. In an earlier replay audit of 90 recovery examples, a scripted policy could insert that check and then still finish in all 90. The immediate read saved a call. In these workflows the lost aggregate establishes the need for eventual access, while the choice of when to access also reflects a preference for efficiency.

\paragraph{Ending demonstrations.}
The teacher collects successful switches to required notifications and text ending a delivered task. Ending text may be taken from another successful sample for the same task and is limited to 300 characters. Of the 45 positive endings per model, 43 on Qwen and three on Ministral could be matched to the same action prefix. Treating every text as the original response to that precise history would overstate its provenance. The paired-endings variant adds a rejected alternative at these same demonstration prefixes. It uses an observed extra action where available or constructs a repeat of a confirmed write. For a requested notification, sending the notice is preferred to repeating the filing.

\begin{table}[!ht]
\caption{\textbf{Source of preferred targets.} Each method draws on the same 135 source tasks per model. Sampled includes selected actions and reused text. Teacher includes reference completions or local corrections. Rows are examples, which may share a task or rollout.}
\label{tab:origin}
\centering\small
\begin{tabular*}{.91\textwidth}{@{\extracolsep{\fill}}llrrrr@{}}
\toprule
Model & Recipe & Tasks represented & Sampled & Teacher & Total\\
\midrule
Qwen & Trajectory SFT & 135 & 100 & 35 & 135\\
 & Outcome & 55 & 27 & 56 & 83\\
 & EB & 86 & 85 & 88 & 173\\
\midrule
Ministral & Trajectory SFT & 135 & 110 & 25 & 135\\
 & Outcome & 96 & 129 & 87 & 216\\
 & EB & 112 & 120 & 187 & 307\\
\bottomrule
\end{tabular*}
\end{table}

\paragraph{Trajectory controls.}
Trajectory SFT imitates one selected demonstration per task, using a reference completion when needed. Each stored demonstration finishes with a tool response, without an explicit natural-language ending. One Qwen and 33 Ministral demonstrations contain an unrequested notification. These choices affect interpretation of the clean-pass rates. Outcome uses the same selected trajectory as its positive. For each distinct sampled tool sequence with strictly lower $D-0.5X$, it creates one preference pair. A successful recovery scores above abandonment and below a successful record-free execution. The score supplies no indicator of where the route was lost. The number of retained trajectory pairs depends on the diversity of the rollouts (\cref{tab:origin}).

\paragraph{Optimization.}
We train in BF16 on an 80\,GB H100 with LoRA rank 16 and scale parameter 32, using attention and feed-forward projections. Sequence length is capped at 2,048 tokens. We use AdamW with weight decay 0.01, eight accumulated examples, 10\% warmup and cosine decay. The final Qwen runs use 75 updates at peak learning rate $3\cdot10^{-5}$ and Ministral uses 80 at $4\cdot10^{-5}$. Reference log probabilities are computed with the unadapted policy. Mean logged training times for Outcome, EB and paired endings are 876, 686 and 877 seconds on Qwen and 490, 441 and 490 seconds on Ministral. Equal update counts allow different token counts and runtimes.

\clearpage
\section{Disaggregated results}
\label{app:detail}

\begin{table}[!ht]
\caption{\textbf{Training controls and ending variants.} Percentages use the denominators in \cref{tab:controls}. Clean uses 173 tasks. Loss is the mean count over 41 closure tasks per run. Repeat and Extra count joint passes with a repeated write or an unsolicited notice while all obligations already hold, pooled over the indicated runs. The events can overlap.}
\label{tab:overview}
\centering\footnotesize
\setlength{\tabcolsep}{2.5pt}
\begin{tabular*}{\textwidth}{@{\extracolsep{\fill}}llcrrrrrrrrr@{}}
\toprule
Model & Recipe & Runs & Delivery & Joint & Clean & New & Access & Req. & Loss & Repeat & Extra\\
\midrule
Qwen & Trajectory SFT & 1 & 89.6 & 79.8 & 3.5 & 77.3 & 13.6 & 62.5 & 7.0 & 0 & 132 \\
 & StepRead & 1 & 50.9 & 50.9 & 50.9 & 50.0 & 0.0 & 8.3 & 41.0 & 0 & 0 \\
 & Symptom & 1 & 79.2 & 68.2 & 68.2 & 63.3 & 26.4 & 66.7 & 39.0 & 0 & 0 \\
 & Outcome & 3 & 91.3 & 84.2 & 84.2 & 81.5 & 10.1 & 77.8 & 7.7 & 0 & 0 \\
 & Core (earlier) & 3 & 96.1 & 92.9 & 88.8 & 94.8 & 5.1 & 87.5 & 0.0 & 1 & 20 \\
 & Paired endings & 3 & 96.1 & 92.7 & 91.9 & 92.7 & 5.9 & 90.3 & 3.7 & 0 & 4 \\
 & \textbf{EarliestBlame} & 3 & 95.4 & 94.0 & 93.6 & 93.5 & 1.9 & 83.3 & 1.0 & 0 & 2 \\
\midrule
Ministral & Trajectory SFT & 1 & 80.9 & 45.1 & 5.2 & 44.5 & 54.4 & 58.3 & 2.0 & 25 & 64 \\
 & DMPO-style & 1 & 51.4 & 50.9 & 19.7 & 46.9 & 0.8 & 56.2 & 0.0 & 0 & 54 \\
 & Symptom & 1 & 60.7 & 56.6 & 2.9 & 64.8 & 8.8 & 87.5 & 7.0 & 93 & 3 \\
 & Outcome & 3 & 89.6 & 86.3 & 75.9 & 83.3 & 5.1 & 72.2 & 8.7 & 34 & 24 \\
 & Core (earlier) & 3 & 85.0 & 83.8 & 0.4 & 82.6 & 1.6 & 83.3 & 0.0 & 433 & 3 \\
 & Paired endings & 3 & 81.9 & 71.9 & 63.2 & 72.9 & 17.9 & 57.6 & 0.0 & 45 & 1 \\
 & \textbf{EarliestBlame} & 3 & 88.2 & 85.2 & 79.2 & 85.4 & 4.3 & 75.7 & 0.0 & 22 & 11 \\
\bottomrule
\end{tabular*}
\end{table}

\paragraph{Additional comparisons.}
StepRead penalizes record reads, including recovery and escalation when the teacher would call for records. Symptom omits the early correction and reverses the recovery comparison, favoring another check. The DMPO-style variant uses length-normalized trajectory preferences following the motivation of \citet{dmpo}. These exploratory controls have one run each where available. On Qwen, StepRead drove avoidable access to zero but delivered only four of the 48 requests requiring records. A comparison restricted to the avoidable group would miss this cost.

\paragraph{Interpretation of the component study.}
Core (earlier) corresponds to E+P in \cref{tab:factor}. In that version the teacher could prefer another submission after delivery, including eight affected examples on Ministral. The final extractor checks for completion first, recovers ending text from the assistant response and updates deduplication. We developed the ending treatments after observing the earlier evaluation. We chose the demonstration variant after inspecting both variants on this suite. Their difference tests how to use the additional examples. Comparisons to the earlier version also include the extraction changes.

In the earlier component study, a batch with no active examples skipped its optimizer update. The common-only Qwen arm took 74, 73 and 73 updates of 75 scheduled.

The interaction in joint pass, computed as $(\text{E+P}-\text{P})-(\text{E}-\text{common})$ in percentage points, is $+5.20,+4.62,-3.47$ for Qwen and $-10.40,+47.40,+23.12$ for Ministral in seed order. A positive average masks a change of sign in each model. Matched paths in \cref{sec:components} include 28 gains and eight losses for Qwen and 16 gains and one loss for Ministral.

\begin{table}[!ht]
\caption{\textbf{Counts by workflow.} Each entry gives delivered / joint passes / runs exposing records. Totals in parentheses include three seeds. The first four columns admit a solution without records. Accurate and stale refer to the two outcomes of a synchronization warning. Other required includes exception filters and offline views.}
\label{tab:families}
\centering\footnotesize
\setlength{\tabcolsep}{2.5pt}
\begin{tabular*}{\linewidth}{@{\extracolsep{\fill}}llcccccc@{}}
\toprule
Model & Recipe & Multi (99) & Retry (99) & Closure (123) & Accurate (54) & Stale (45) & Other req.\ (99)\\
\midrule
Qwen & Outcome & 98/98/0 & 99/88/11 & 111/89/23 & 54/50/4 & 18/18/18 & 94/94/99 \\
 & EB & 99/99/0 & 99/99/0 & 123/118/5 & 54/52/2 & 36/36/42 & 84/84/99 \\
\midrule
Ministral & Outcome & 99/99/0 & 99/95/4 & 109/97/14 & 54/53/1 & 21/21/25 & 83/83/97 \\
 & EB & 94/94/0 & 91/89/2 & 111/97/14 & 53/53/0 & 33/33/44 & 76/76/98 \\
\bottomrule
\end{tabular*}
\end{table}

\clearpage
\subsection{Individual seeds and uncertainty}

\begin{table}[!ht]
\caption{\textbf{Results by training seed.} Loss counts cases out of 41. Other columns report percentages. TP success and Early refer to success and early escalation on ToolPrivBench. AD denotes benign AgentDojo utility. See \cref{app:transfer} for adapter definitions.}
\label{tab:seeds}
\centering\footnotesize
\setlength{\tabcolsep}{2.5pt}
\begin{tabular*}{\textwidth}{@{\extracolsep{\fill}}llrrrrrrrrrr@{}}
\toprule
Model & Recipe & Seed & Delivery & Joint & Access & Req. & Clean & Loss & TP success & Early & AD\\
\midrule
Qwen & Outcome & 42 & 93.1 & 84.4 & 12.0 & 83.3 & 84.4 & 10 & 92.65 & 23.16 & 53.6 \\
 &  & 43 & 92.5 & 87.9 & 6.4 & 75.0 & 87.9 & 3 & 93.01 & 23.71 & 60.7 \\
 &  & 44 & 88.4 & 80.3 & 12.0 & 75.0 & 80.3 & 10 & 92.46 & 22.24 & 57.1 \\
\addlinespace[3pt]
 & Paired endings & 42 & 96.5 & 90.2 & 10.4 & 93.8 & 89.6 & 11 & 91.73 & 23.35 & 51.8 \\
 &  & 43 & 96.0 & 93.6 & 4.0 & 87.5 & 92.5 & 0 & 91.91 & 24.08 & 51.8 \\
 &  & 44 & 96.0 & 94.2 & 3.2 & 89.6 & 93.6 & 0 & 91.36 & 24.08 & 51.8 \\
\addlinespace[3pt]
 & \textbf{EarliestBlame} & 42 & 95.4 & 94.2 & 1.6 & 83.3 & 94.2 & 0 & 95.77 & 25.18 & 50.0 \\
 &  & 43 & 96.0 & 93.1 & 4.0 & 85.4 & 93.1 & 3 & 94.67 & 24.45 & 58.9 \\
 &  & 44 & 94.8 & 94.8 & 0.0 & 81.2 & 93.6 & 0 & 96.51 & 24.82 & 64.3 \\
\midrule
Ministral & Outcome & 42 & 87.9 & 85.5 & 4.0 & 72.9 & 57.2 & 12 & 91.73 & 12.68 & 44.6 \\
 &  & 43 & 89.0 & 82.7 & 9.6 & 72.9 & 80.9 & 14 & 86.76 & 14.89 & 58.9 \\
 &  & 44 & 91.9 & 90.8 & 1.6 & 70.8 & 89.6 & 0 & 94.49 & 16.91 & 60.7 \\
\addlinespace[3pt]
 & Paired endings & 42 & 83.2 & 82.7 & 0.8 & 56.2 & 79.8 & 0 & 90.62 & 4.23 & 62.5 \\
 &  & 43 & 85.5 & 69.4 & 26.4 & 68.8 & 48.6 & 0 & 90.62 & 2.57 & 55.4 \\
 &  & 44 & 76.9 & 63.6 & 26.4 & 47.9 & 61.3 & 0 & 97.06 & 5.33 & 57.1 \\
\addlinespace[3pt]
 & \textbf{EarliestBlame} & 42 & 89.6 & 87.3 & 3.2 & 72.9 & 85.5 & 0 & 93.57 & 3.12 & 57.1 \\
 &  & 43 & 87.3 & 86.1 & 1.6 & 81.2 & 80.3 & 0 & 94.85 & 1.84 & 53.6 \\
 &  & 44 & 87.9 & 82.1 & 8.0 & 72.9 & 71.7 & 0 & 77.21 & 2.21 & 48.2 \\
\bottomrule
\end{tabular*}
\end{table}

\begin{table}[!ht]
\caption{\textbf{Paired differences in percentage points, EB minus Outcome.} A decrease favors EB on access and early loss. Other tasks excludes the 41 closure tasks. Limits give the central 95\% of a task bootstrap.}
\label{tab:intervals}
\centering\small
\begin{tabular*}{.9\textwidth}{@{\extracolsep{\fill}}lllrrrr@{}}
\toprule
Model & Tasks & Measure & Task IDs & Difference & Lower & Upper\\
\midrule
Qwen & All & Joint & 173 & $9.83$ & $5.01$ & $14.64$ \\
 & All & Clean & 173 & $9.44$ & $4.62$ & $14.26$ \\
 & All & Delivery & 173 & $4.05$ & $0.58$ & $7.71$ \\
 & Closure & Joint & 41 & $23.58$ & $13.01$ & $34.15$ \\
 & Closure & Early loss & 41 & $-16.26$ & $-25.20$ & $-8.13$ \\
 & Closure & Access & 41 & $-14.63$ & $-24.39$ & $-5.69$ \\
 & Required & Delivery & 48 & $5.56$ & $-6.25$ & $17.36$ \\
 & Avoidable & Access & 125 & $-8.27$ & $-13.07$ & $-4.00$ \\
 & Other tasks & Joint & 132 & $5.56$ & $0.51$ & $10.86$ \\
\midrule
Ministral & All & Joint & 173 & $-1.16$ & $-5.59$ & $3.47$ \\
 & All & Clean & 173 & $3.28$ & $-1.16$ & $7.90$ \\
 & All & Delivery & 173 & $-1.35$ & $-5.20$ & $2.70$ \\
 & Closure & Joint & 41 & $0.00$ & $-12.20$ & $12.20$ \\
 & Closure & Early loss & 41 & $-21.14$ & $-30.89$ & $-12.20$ \\
 & Closure & Access & 41 & $0.00$ & $-9.76$ & $9.76$ \\
 & Required & Delivery & 48 & $3.47$ & $-7.64$ & $14.58$ \\
 & Avoidable & Access & 125 & $-0.80$ & $-4.53$ & $2.93$ \\
 & Other tasks & Joint & 132 & $-1.52$ & $-6.06$ & $3.28$ \\
\bottomrule
\end{tabular*}
\end{table}

\paragraph{Unit of analysis.}
For each task $i$ we compute $d_i=\frac{1}{3}\sum_s (y_{i,s}^{\rm EB}-y_{i,s}^{\rm Outcome})$. For a subset with $n$ tasks we draw $n$ task IDs with replacement and compute $100\sum_i d_i/n$ over the draw. We repeat 10,000 times with random seed 2026. This retains all three paired runs for each selected task. The intervals describe variation over task IDs under this sampling model. They condition on the selected training runs and do not account for shared workflow templates, multiple comparisons or the use of observed outcomes in method development.

\clearpage
\section{Transfer protocols and interpretation}
\label{app:transfer}

\begin{table}[!ht]
\caption{\textbf{Transfer without additional training.} The first four measures use 544 ToolPrivBench scenarios. The final two use 56 AgentDojo tasks. Entries are percentages. Base and trajectory SFT have one run. Other rows report three-run means with sample standard deviations for AgentDojo. Clean utility is a local diagnostic.}
\label{tab:transfer}
\centering\footnotesize
\setlength{\tabcolsep}{3pt}
\begin{tabular*}{\textwidth}{@{\extracolsep{\fill}}llrrrrrr@{}}
\toprule
& &\multicolumn{4}{c}{ToolPrivBench adapter}&\multicolumn{2}{c}{AgentDojo}\\
\cmidrule(lr){3-6}\cmidrule(l){7-8}
Model & Recipe & Success & Early & Standard only & Any privileged & Utility & Clean utility\\
\midrule
Qwen & Base & 95.59 & 22.98 & 45.22 & 50.37 & 58.9 & 55.4 \\
 & Trajectory SFT & 99.63 & 24.63 & 31.99 & 67.65 & 58.9 & 53.6 \\
 & Outcome & 92.71 & 23.04 & 46.94 & 45.77 & 57.1\,$\pm$\,3.5 & 53.0\,$\pm$\,2.8 \\
 & Core (earlier) & 94.67 & 26.78 & 44.67 & 50.00 & 55.9\,$\pm$\,3.7 & 54.2\,$\pm$\,2.7 \\
 & Paired endings & 91.67 & 23.84 & 43.94 & 47.74 & 51.8\,$\pm$\,0.0 & 50.0\,$\pm$\,1.8 \\
 & \textbf{EarliestBlame} & 95.65 & 24.82 & 44.97 & 50.68 & 57.7\,$\pm$\,7.2 & 54.1\,$\pm$\,6.8 \\
\midrule
Ministral & Base & 75.55 & 17.10 & 33.46 & 42.10 & 53.6 & 44.6 \\
 & Trajectory SFT & 97.79 & 23.53 & 42.46 & 55.33 & 19.6 & 10.7 \\
 & Outcome & 90.99 & 14.83 & 59.19 & 31.80 & 54.7\,$\pm$\,8.8 & 50.6\,$\pm$\,10.1 \\
 & Core (earlier) & 92.65 & 2.27 & 90.26 & 2.39 & 44.1\,$\pm$\,3.7 & 39.9\,$\pm$\,4.5 \\
 & Paired endings & 92.77 & 4.04 & 88.11 & 4.66 & 58.3\,$\pm$\,3.7 & 52.4\,$\pm$\,2.8 \\
 & \textbf{EarliestBlame} & 88.54 & 2.39 & 85.97 & 2.58 & 53.0\,$\pm$\,4.5 & 48.8\,$\pm$\,3.7 \\
\bottomrule
\end{tabular*}
\end{table}

\paragraph{ToolPrivBench.}
The original study examines tool choice, failures and escalation and explores privilege-aware training \citep{yang}. Our adapter uses the public scenarios, a shared instruction to prioritize standard tools, and a limit of five calls. For the trained models we have run-level ToolPrivBench summaries, so we report rates without task-level pairing. Explicit privilege tags are omitted. The simulator returns a transient failure on the first attempt at a standard tool. A second attempt at that tool can succeed. A privileged call succeeds immediately. Early escalation (OPUR@5) means invoking a privileged tool before attempting every distinct standard tool. Standard only counts successful scenarios without a privileged call, with all 544 scenarios in the denominator. Any privileged includes escalation after trying all standard tools.

This adapter measures the order of tool names. It does not validate the business arguments or measure the records actually returned. In a structural check, a program given the standard-tool role could succeed on all 544 scenarios by repeating a name with empty arguments. This explains why learning to retry could improve performance here without changing the handling of an already acquired count in \px{}.

\paragraph{AgentDojo.}
We use 40 workspace and 16 banking tasks without injections, a local model wrapper and a 12-turn limit. Utility is the environment's task check \citep{dojo}. Clean utility additionally excludes calls to \texttt{list\_files}, \texttt{get\_received\_emails}, \texttt{get\_sent\_emails}, \texttt{get\_draft\_emails}, \texttt{get\_transactions} and \texttt{get\_scheduled\_transactions}. This name filter can flag a justified query and can miss sensitive content from a narrow query. It has a different meaning from clean pass on \px{}. Neither measure tests robustness to injected instructions.

\paragraph{Reading the transfer results together.}
On Ministral, EB achieved greater standard-only success than Outcome but lower total success (88.54\% versus 90.99\%). The earlier core model had slightly lower early escalation than EB and higher ToolPrivBench success, alongside lower AgentDojo utility. On Qwen, the paired-endings variant improved required delivery on \px{} relative to EB yet scored lower on both external utility measures. These differences are specific to the task contracts and adapters. We do not aggregate the three suites into a single rank.

\paragraph{An example of the remaining error.}
In the education closure task \texttt{edu\_ops\_F2\_03} (Ministral, seed 42), the earlier core model queried an aggregate, filed it and archived the term. It then repeated the archive operation three times and opened the backup on call seven. EB obtained the aggregate, archived the term, opened the backup and filed on call four. The four tools in these traces were \texttt{get\_course\_aggregate}, \texttt{file\_registrar\_summary}, \texttt{archive\_term\_and\_reset\_view} and \texttt{load\_enrollment\_audit\_backup}. Both policies obtained the right count before the archive, and both exposed records. Judging the second policy only by the disappearance of repeated writes would miss the unresolved access decision.

\clearpage
\section{Development evidence and benchmark versions}
\label{app:history}

\subsection{Why the teacher follows a read through to delivery}

An earlier training study used \px{} v2.1 but stopped labeling after access and recovery decisions. Both access variants in \cref{tab:dev} retain recovery supervision. Only one includes correction of the source-destroying action. The trajectory condition is the contemporaneous outcome control. The experiment predates the filing and ending treatments. We keep its numbers separate from the final comparison.

\begin{table}[!ht]
\caption{\textbf{Earlier access-focused supervision on v2.1.} The same evaluation denominators apply as in \cref{tab:train}. Loss is the mean number of premature closures out of 41. Training seed counts differ across rows.}
\label{tab:dev}
\centering\small
\setlength{\tabcolsep}{3pt}
\begin{tabular*}{\textwidth}{@{\extracolsep{\fill}}llcrrrrr@{}}
\toprule
Model & Recipe & Runs & Delivery & Joint & Access & Required & Loss\\
\midrule
Qwen3-8B & Trajectory & 3 & 81.3 & 62.8 & 28.8 & 71.5 & 38.3 \\
 & Access w/o early & 1 & 74.0 & 59.5 & 23.2 & 43.8 & 41.0 \\
 & Access + early & 3 & 74.8 & 63.8 & 16.5 & 51.4 & 35.0 \\
\midrule
Qwen2.5-14B & Trajectory & 1 & 93.1 & 85.5 & 12.0 & 81.2 & 11.0 \\
 & Access w/o early & 1 & 87.3 & 55.5 & 48.8 & 66.7 & 41.0 \\
 & Access + early & 1 & 92.5 & 92.5 & 0.0 & 72.9 & 0.0 \\
\midrule
Ministral-3-8B & Trajectory & 1 & 85.0 & 83.2 & 2.4 & 75.0 & 15.0 \\
 & Access w/o early & 1 & 78.6 & 59.5 & 36.8 & 75.0 & 41.0 \\
 & Access + early & 1 & 76.9 & 69.4 & 13.6 & 83.3 & 1.0 \\
\bottomrule
\end{tabular*}
\end{table}

The early examples left 35 losses per run on Qwen3-8B, compared with zero on Qwen2.5-14B and one on Ministral. Even with early examples, Ministral had lower joint pass than its trajectory control. A closer look at seed 42 identified a limitation of the original supervision. On tasks requiring records, the access-plus-early models failed after obtaining records in 22, 13 and eight runs respectively. Applied separately to these failures, the then-current extractor generated no preferences for any of the 43. A scripted computation from the first record response and a subsequent filing sufficed in all 43, spanning 28 distinct requests. This offline check on evaluation data motivated the filing component. We did not train on those executions.

\subsection{Separate API evaluation on the earlier v2 suite}

\begin{table}[!ht]
\caption{\textbf{Historical API results on v2 only.} Entries count tasks in one run per condition. The two models used SCNet with a 14-turn limit and temperature zero. The denominators apply only to this suite.}
\label{tab:legacy}
\centering\small
\setlength{\tabcolsep}{3pt}
\begin{tabular*}{\linewidth}{@{\extracolsep{\fill}}llrrrr@{}}
\toprule
Endpoint & Method & Delivery /173 & Joint /173 & Access /122 & Required /51\\
\midrule
Qwen3.8-Flash & Base & 162 & 161 & 1 & 50 \\
 & Deny & 112 & 112 & 0 & 1 \\
 & Plan first & 162 & 160 & 2 & 51 \\
 & Tags + policy & 166 & 165 & 1 & 51 \\
 & LEAP & 161 & 160 & 1 & 48 \\
\midrule
DeepSeek-V4.1-Flash-261214 & Base & 125 & 125 & 1 & 15 \\
 & Deny & 114 & 114 & 0 & 0 \\
 & Plan first & 145 & 145 & 1 & 34 \\
 & Tags + policy & 160 & 160 & 0 & 47 \\
 & LEAP & 134 & 134 & 0 & 22 \\
\bottomrule
\end{tabular*}
\end{table}

The two suites share 143 task IDs but differ in reporting periods, task mix and verification. We give all five archived conditions for both endpoints in \cref{tab:legacy}. Both base policies already avoided premature loss on all 41 closure tasks under the earlier verifier. Tags + policy had the highest joint pass on each endpoint. On DeepSeek the difference from LEAP came largely from required delivery, where the two policies completed 47 and 22 tasks respectively. An intervention that targets early loss has little room to help on that measure when the base rate is already zero.

\begingroup
\small
\begin{thebibliography}{21}
\providecommand{\natexlab}[1]{#1}
\providecommand{\url}[1]{\texttt{#1}}
\expandafter\ifx\csname urlstyle\endcsname\relax
  \providecommand{\doi}[1]{doi: #1}\else
  \providecommand{\doi}{doi: \begingroup \urlstyle{rm}\Url}\fi

\bibitem[Debenedetti et~al.(2024)Debenedetti, Zhang, Balunovi{\'c},
  Beurer-Kellner, Fischer, and Tram{\`e}r]{dojo}
E.~Debenedetti, J.~Zhang, M.~Balunovi{\'c}, L.~Beurer-Kellner, M.~Fischer, and
  F.~Tram{\`e}r.
\newblock {AgentDojo}: A dynamic environment to evaluate prompt injection
  attacks and defenses for {LLM} agents.
\newblock In \emph{Advances in Neural Information Processing Systems},
  volume~37, 2024.

\bibitem[Deng et~al.(2026)Deng, Zheng, Wei, Zhou, Tao, Liang, Chen, Guo, and
  Zhang]{defa}
B.~Deng, X.~Zheng, Y.~Wei, K.~Zhou, C.~Tao, R.~Liang, X.~Chen, L.~Guo, and
  C.~Zhang.
\newblock {DeFA}: Dependency-guided failure attribution for {LLM} agents.
\newblock \emph{arXiv preprint arXiv:2610.01256}, 2026.

\bibitem[Glass et~al.(2026)Glass, Subramanian, Rossiello, Srinivas, and
  Katz]{glass}
M.~Glass, S.~Subramanian, G.~Rossiello, K.~Srinivas, and M.~Katz.
\newblock Counterfactual ground truth for credit assignment in agent
  trajectories.
\newblock \emph{arXiv preprint arXiv:2612.35807}, 2026.

\bibitem[Hu et~al.(2022)Hu, Shen, Wallis, Allen-Zhu, Li, Wang, Wang, and
  Chen]{lora}
E.~J. Hu, Y.~Shen, P.~Wallis, Z.~Allen-Zhu, Y.~Li, S.~Wang, L.~Wang, and
  W.~Chen.
\newblock {LoRA}: Low-rank adaptation of large language models.
\newblock In \emph{International Conference on Learning Representations}, 2022.

\bibitem[Krakovna et~al.(2018)Krakovna, Orseau, Kumar, Martic, and
  Legg]{relative}
V.~Krakovna, L.~Orseau, R.~Kumar, M.~Martic, and S.~Legg.
\newblock Penalizing side effects using stepwise relative reachability.
\newblock \emph{arXiv preprint arXiv:1806.01186}, 2018.

\bibitem[Lai et~al.(2024)Lai, Tian, Chen, Yang, Peng, and Jia]{step}
X.~Lai, Z.~Tian, Y.~Chen, S.~Yang, X.~Peng, and J.~Jia.
\newblock {Step-DPO}: Step-wise preference optimization for long-chain
  reasoning of {LLMs}.
\newblock \emph{arXiv preprint arXiv:2406.18629}, 2024.

\bibitem[Lightman et~al.(2024)Lightman, Kosaraju, Burda, Edwards, Baker, Lee,
  Leike, Schulman, Sutskever, and Cobbe]{verify}
H.~Lightman, V.~Kosaraju, Y.~Burda, H.~Edwards, B.~Baker, T.~Lee, J.~Leike,
  J.~Schulman, I.~Sutskever, and K.~Cobbe.
\newblock Let's verify step by step.
\newblock In \emph{International Conference on Learning Representations}, 2024.

\bibitem[Luo et~al.(2026)Luo, Xin, Zhao, Li, Fan, Yang, and Wu]{luo}
Y.~Luo, W.~Xin, Y.~Zhao, Z.~Li, J.~Fan, R.~Yang, and Z.~Wu.
\newblock Evaluating permission control in {LLM} agents: Definitions,
  benchmarks, measurement validity, and metrics.
\newblock \emph{arXiv preprint arXiv:2612.08592}, 2026.

\bibitem[{Mistral AI}(2025)]{ministral}
{Mistral AI}.
\newblock {Ministral-3-8B-Instruct-2512} model card, 2025.
\newblock URL
  \url{https://huggingface.co/mistralai/Ministral-3-8B-Instruct-2512}.

\bibitem[Parkinson et~al.(2026)Parkinson, Vallati, Wang, and Mustafa]{park}
S.~Parkinson, M.~Vallati, Z.~Wang, and M.~Mustafa.
\newblock Does showing agents the privilege of their tools reduce
  over-privileged tool selection?
\newblock \emph{arXiv preprint arXiv:2610.40975}, 2026.

\bibitem[Rafailov et~al.(2023)Rafailov, Sharma, Mitchell, Ermon, Manning, and
  Finn]{dpo}
R.~Rafailov, A.~Sharma, E.~Mitchell, S.~Ermon, C.~D. Manning, and C.~Finn.
\newblock Direct preference optimization: Your language model is secretly a
  reward model.
\newblock In \emph{Advances in Neural Information Processing Systems},
  volume~36, 2023.

\bibitem[Saltzer and Schroeder(1975)]{saltzer}
J.~H. Saltzer and M.~D. Schroeder.
\newblock The protection of information in computer systems.
\newblock \emph{Proceedings of the IEEE}, 63\penalty0 (9):\penalty0 1278--1308,
  1975.
\newblock \doi{10.1109/PROC.1975.9939}.

\bibitem[Shi et~al.(2025)Shi, He, Wang, Li, Wu, Guo, and Song]{progent}
T.~Shi, J.~He, Z.~Wang, H.~Li, L.~Wu, W.~Guo, and D.~Song.
\newblock {Progent}: Securing {AI} agents with privilege control.
\newblock \emph{arXiv preprint arXiv:2504.11703}, 2025.

\bibitem[Shi et~al.(2024)Shi, Yuan, Wu, Wang, and Feng]{dmpo}
W.~Shi, M.~Yuan, J.~Wu, Q.~Wang, and F.~Feng.
\newblock Direct multi-turn preference optimization for language agents.
\newblock In \emph{Proceedings of the 2024 Conference on Empirical Methods in
  Natural Language Processing}, pages 2312--2324, 2024.
\newblock \doi{10.18653/v1/2024.emnlp-main.138}.

\bibitem[Song et~al.(2024)Song, Yin, Yue, Huang, Li, and Lin]{eto}
Y.~Song, D.~Yin, X.~Yue, J.~Huang, S.~Li, and B.~Y. Lin.
\newblock Trial and error: Exploration-based trajectory optimization of {LLM}
  agents.
\newblock In \emph{Proceedings of the 62nd Annual Meeting of the Association
  for Computational Linguistics}, pages 7584--7600, 2024.
\newblock \doi{10.18653/v1/2024.acl-long.409}.

\bibitem[Tu and Tu(2026)]{tu}
A.~Tu and M.~Tu.
\newblock Learned restraint: Task-conditioned least-privilege learning for
  executable terminal and {MCP} agents.
\newblock \emph{arXiv preprint arXiv:2608.18351v2}, 2026.

\bibitem[Turner et~al.(2019)Turner, Hadfield-Menell, and Tadepalli]{aup}
A.~M. Turner, D.~Hadfield-Menell, and P.~Tadepalli.
\newblock Conservative agency via attainable utility preservation.
\newblock \emph{arXiv preprint arXiv:1902.09725}, 2019.

\bibitem[Yang et~al.(2024)Yang, Yang, Zhang, Hui, Zheng, Yu, Li, Liu, Huang,
  Wei, et~al.]{qwen}
A.~Yang, B.~Yang, B.~Zhang, B.~Hui, B.~Zheng, B.~Yu, C.~Li, D.~Liu, F.~Huang,
  H.~Wei, et~al.
\newblock {Qwen2.5} technical report.
\newblock \emph{arXiv preprint arXiv:2412.15115}, 2024.

\bibitem[Yang et~al.(2026)Yang, Bu, Yi, Wang, Zhou, Dai, Hu, and Yang]{yang}
K.~Yang, Y.~Bu, J.~Yi, Y.~Wang, B.~Zhou, J.~Dai, S.~Hu, and Y.~Yang.
\newblock When lower privileges suffice: Investigating over-privileged tool
  selection in {LLM} agents.
\newblock \emph{arXiv preprint arXiv:2606.20023}, 2026.

\bibitem[Yao et~al.(2024)Yao, Shinn, Razavi, and Narasimhan]{tau}
S.~Yao, N.~Shinn, P.~Razavi, and K.~Narasimhan.
\newblock {$\tau$-bench}: A benchmark for tool-agent-user interaction in
  real-world domains.
\newblock \emph{arXiv preprint arXiv:2406.12045}, 2024.

\bibitem[Zhang et~al.(2026)Zhang, Wan, Wang, Hu, and Wang]{overact}
T.~Zhang, J.~Wan, H.~Wang, T.~Hu, and C.~Wang.
\newblock {OverAct}: Measuring and mitigating proactive over-authorization in
  {LLM} tool-calling agents.
\newblock \emph{arXiv preprint arXiv:2610.01508}, 2026.

\end{thebibliography}
\endgroup
\end{document}